\documentclass[10pt,twocolumn,letterpaper]{article}

\usepackage[pagenumbers]{cvpr} 

\usepackage[english]{babel}
\usepackage{mwe}
\usepackage{amsfonts}
\usepackage{sidecap}
\sidecaptionvpos{figure}{t}

\usepackage{booktabs}
\usepackage{siunitx}
\usepackage{makecell}

\newcommand{\myref}[2]{%
  \hyperref[#2]{#1~\ref*{#2}}%
}

\makeatletter
\renewcommand\paragraph{\@startsection{paragraph}{4}{\z@}%
  {1ex \@plus.5ex \@minus.2ex}{-1em}{\normalfont\normalsize\bfseries}}
\makeatother

\usepackage{multirow}

\definecolor{hrcolor-links}{RGB}{193,38,1}
\definecolor{hrcolor-urls}{RGB}{9,46,171}
\definecolor{hrcolor-cite}{RGB}{47,143,0}

\usepackage[pagebackref]{hyperref}
\hypersetup{
	breaklinks=true,
	pdfpagemode={UseOutlines},
	plainpages=false,
	pdftitle={Homographic Navigation: Learning to Guide Planar Capture from a Single Reference Image},
	pdfauthor={Dominik Kroupa, Marek Vaško, Adam Herout},
	pdfkeywords={},
	linkcolor=hrcolor-links,
	citecolor=hrcolor-cite,
	urlcolor=hrcolor-urls,
	colorlinks=true
}

\title{Homographic Navigation:\\Learning to Guide Planar Capture from a Single Reference Image}

\author{Dominik Kroupa \quad Marek Vaško \quad Adam Herout
\vspace{0.5em}\\
Graph@FIT, Brno University of Technology, Faculty of Information Technology \\
\tt\small \{ikroupa, ivasko, herout\}@fit.vut.cz
}

\begin{document}
\maketitle

\begin{abstract}
Planar alignment is usually solved after capture, by estimating a homography between an arbitrary image and a reference. We instead consider \textbf{homographic navigation}: guiding the camera itself to a prescribed view of a planar target, specified by a single reference image. We focus on the perception core of such guidance, \ie recognizing the artifact and estimating its homography.

From the single annotated reference image, we generate unlimited synthetic training data via homographic augmentation and train a single-shot model for joint recognition and localization of multiple artifacts (physical objects with a rectangular planar target) through sparse keypoint prediction. This initial model then pseudo-labels frames harvested from unlabeled in-the-wild videos, allowing it to bootstrap itself by gradually learning from increasingly difficult real data. To address precision under limited model input resolution, we introduce a two-pass inference scheme with global detection followed by localized refinement, and a Stable Warp training strategy that significantly improves accuracy, particularly in the high-precision regime.

Experiments on a new benchmark of real smartphone captures of $23$ artifacts show that HomoNav clearly outperforms a broad range of sparse and dense matchers in overall accuracy, although it operates on strongly downscaled inputs and must also recognize the artifact.
\end{abstract}

\section{Introduction}
\label{sec:intro}

Capturing images of planar surfaces in a precise and re\-pea\-ta\-ble manner is a fundamental requirement in many real-world applications, including condition monitoring, surface inspection, and physical object identification. In such settings, the goal is not merely to recognize or detect an object, but to acquire images under consistent geometric configurations so that meaningful and detailed comparisons can be made across time, devices, or environments (see~\myref{Figure}{fig:motivation}).

\begin{figure*}
    \centering
    \includegraphics[width=\linewidth]{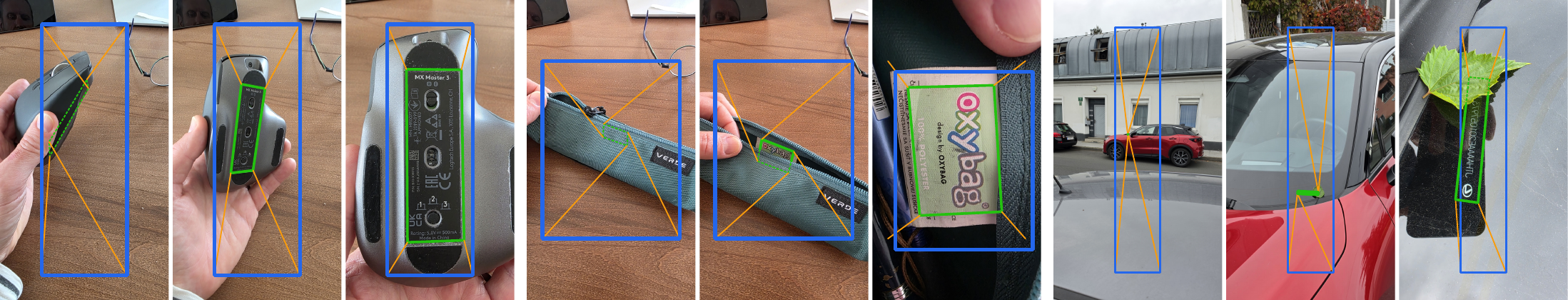}
    \caption{Homographic navigation should guide the user to a highly detailed and consistent capture of a planar surface, even in challenging conditions -- in-the-wild lighting and scene arrangement, and occlusion.}
    \label{fig:motivation}
\end{figure*}

Planar alignment is traditionally solved by homography estimation, from feature matching with robust fitting to deep models that regress homographies or learn correspondences~\cite{detone2016deep, zhu2024mcnet, he2026homofm, zhou2023transformer}, and is central to planar object tracking and augmented reality. Yet these methods still degrade under occlusion, extreme viewpoints, appearance changes, and domain shifts~\cite{liu2023planartrack, luo2023homography_review}. More importantly, the homography is always the \emph{output} of inference: it aligns images after capture, but does not address \textbf{how an image should be acquired so that} a desired alignment is obtained reliably.

In this work, we introduce \textbf{homographic navigation}, a framework in which homography is elevated from a prediction target to an organizing variable that jointly structures acquisition, learning, and evaluation. Rather than treating alignment as a passive estimation task, we consider how camera motion can be guided so that a planar region of interest is captured in a predefined geometric configuration. The central objective is therefore to enable a form of acquisition in which correct alignment becomes a direct consequence of the camera pose, rather than an uncertain post hoc estimate (\myref{Section}{sec:framework}).

Each physical object, \textbf{artifact}, defines a planar region of interest and is modeled at the instance level. The overall learning framework is organized as a two-phase process. In the first phase, a model is learned from a single reference image using synthetic homographic augmentation, enabling initial recognition and localization with minimal user input. In the second phase, the model is further improved by harvesting additional training data from unlabeled in-the-wild videos, where geometrically self-consistent predictions provide diverse real examples. This progressively expands the training distribution and allows the model to adapt to real-world appearance and viewpoint variation while maintaining geometric consistency.

Within this two-phase framework, a single network jointly recognizes the artifact and localizes its keypoints by heatmap regression~\cite{xiao2018simple}. The predicted keypoints provide correspondences for homography estimation.

We evaluate on a new benchmark of $23$ artifacts: $280$ unconstrained smartphone photos with ground-truth homographies averaged over multiple human annotators, complemented by $2000$ images obtained by perturbing these photos with known homographies. Trained from just one annotated image per artifact and unlabeled videos, HomoNav outperforms nine sparse and dense matchers (\eg SIFT, SuperPoint+LightGlue, LoFTR, RoMa) in overall accuracy, even though the matchers are given the artifact identity, full-resolution images, and rotation test-time augmentation, while HomoNav recognizes the artifact itself from strongly downscaled inputs. The model's own pseudo-labels prove to be better supervision than a full-resolution matcher teacher (SIFT with RoMa~v2 fallback), and two-pass inference combined with Stable Warp training is essential for precise alignment.

In summary, the contributions of this work are:
\begin{itemize}
    \item We introduce homographic navigation, a framework that treats homography as an organizing variable for camera guidance, learning, and evaluation, and address its perception core: real-time artifact recognition and homography estimation.
    \item We design a two-phase training pipeline requiring no additional labeling: the first phase learns from a single heavily augmented sample, and the second phase harvests frames from unlabeled videos and trains on them.
    \item We propose two-pass inference with focused re-sampling and Stable Warp training, which let a single low-resolution model reach high geometric precision.
    \item We introduce a dataset of real smartphone captures of $23$ artifacts, augmented with known homographic perturbations, with consistent homography annotations supporting systematic evaluation of geometric accuracy.
\end{itemize}

\section{Related Work}
\label{sec:related}

\paragraph{Visual Servoing and Guided Capture}
Steering a camera to a pose given by a reference image is the problem of visual servoing~\cite{chaumette2006visual, chaumette2007visual}; 2\textonehalf{}D visual servoing~\cite{malis1999visual} drives the control law by decomposing the homography between the current and the desired view of a plane, the conceptual precursor of homographic navigation. Computational rephotography~\cite{bae2010computational} guides a human back to the viewpoint of a reference photograph. Both focus on the control loop and assume the homography or pose can be reliably estimated from feature matches to a known reference; we address the perception side: recognizing the artifact and estimating its homography in the wild, in real time, learning from a single image.

\paragraph{Planar Alignment and Tracking}
AR systems relate the camera to a plane via fiducial markers~\cite{garrido2014aruco} or natural image targets tracked by feature matching~\cite{wagner2010realtime}. Planar object trackers, evaluated on POT-210/280~\cite{liang2018pot210, liang2021pot280} and PlanarTrack~\cite{liu2023planartrack}, range from graph matching~\cite{wang2018gracker} to homography decomposition~\cite{cao2022homography}, weighted optical flow~\cite{serych2023planar}, and joint visibility and confidence modeling~\cite{zhang2022hvcnet}. They propagate a first-frame initialization across arbitrary viewpoints and still degrade under real-world variability~\cite{liu2023planartrack}; we recognize and localize the artifact per frame and use temporal continuity only to focus the next pass.

\paragraph{Homography Estimation and Matching}
Networks regress homographies end-to-end~\cite{detone2016deep}, with unsupervised objectives~\cite{nguyen2018unsupervised, zhang2020content}, realistic training data~\cite{jiang2023supervised}, iterative refinement~\cite{cao2022iterative, cao2023recurrent}, attention and efficient correlation~\cite{zhou2023transformer, zhu2024mcnet}, or flow matching~\cite{he2026homofm}. Alternatively, a homography is fitted to correspondences from learned sparse~\cite{sarlin2020superglue, lindenberger2023lightglue} or dense~\cite{sun2021loftr, edstedt2023dkm, edstedt2024roma, edstedt2025romav2harderbetter} matchers, which are generic and pairwise (the reference must be known) and costly on mobile hardware. Pose regression~\cite{kendall2015posenet} lags behind geometry-based methods~\cite{sattler2019understanding}. All estimate the homography of an arbitrary given image and must be accurate for any viewpoint; we guide acquisition instead, so that every estimate is made relative to one known view, and correct alignment follows from the camera pose.

\paragraph{Synthetic Data and Self-Supervision}
Cut-paste synthesis~\cite{dwibedi2017cut} and domain randomization~\cite{tobin2017domain} let detectors trained on synthetic data transfer to real images; Phase One uses a planar homography as the renderer. Self-supervision can come from homography consistency~\cite{muller2023self}, confidence-based self-training~\cite{cascante2021curriculum}, or test-time augmentation consistency~\cite{conde2023tta}. Closest to our two phases is SuperPoint's homographic adaptation~\cite{detone2018superpoint}, which bootstraps a detector from synthetic shapes and self-labels real images by aggregating responses over random homographies. We instead learn instance-specific keypoints with fixed semantics, not generic in\-te\-rest points, and pseudo-label unlabeled videos of known artifacts, filtering predictions by geometric self-consistency with their planar structure.

\paragraph{Coarse-to-Fine Refinement}
Cascaded regressors train each stage on the estimates of the previous one~\cite{dollar2010cascaded, cai2018cascade}; 6D pose refiners~\cite{li2018deepim, labbe2020cosypose} train a dedicated network on small perturbations of the ground-truth pose. Our two-pass in\-fe\-rence is coarse-to-fine as well, but Stable Warp (\myref{Section}{sec:two-pass-inference}) trains one network on a mixture of wide-range and near-canonical views, so the same weights serve both passes.

\section{Homographic Navigation Framework}
\label{sec:framework}

We introduce \emph{homographic navigation} as a framework for geometry-driven image acquisition, in which camera motion, learning, and alignment are unified through planar homography. The central idea is to move from inference-centric formulations, where alignment is estimated after capture, to acquisition-aware systems in which the camera is guided toward a configuration that directly yields the desired geometric alignment. In this paper, we focus on the perception core that such guidance requires, \ie re\-cog\-ni\-zing the artifact and estimating its homography in real time from a single reference image; the guidance itself is demonstrated by prototype AR features (videos in \myref{Appendix}{sec:supplementary-videos}).

An overview of the framework is shown in \myref{Figure}{fig:homonav-framework}. The system is organized as a two-phase learning process centered on artifact-specific models. Each artifact is defined by a planar region of interest, specified in a single reference image by an axis-aligned bounding box; we use a box for simplicity of annotation, but a general quadrilateral could be used as well. From this minimal input, the system learns to localize the region and estimate its geometric configuration under varying conditions.  The learned model predicts sparse keypoints and associated confidence measures.

\begin{figure}[t]
    \centering
    \includegraphics[width=\linewidth]{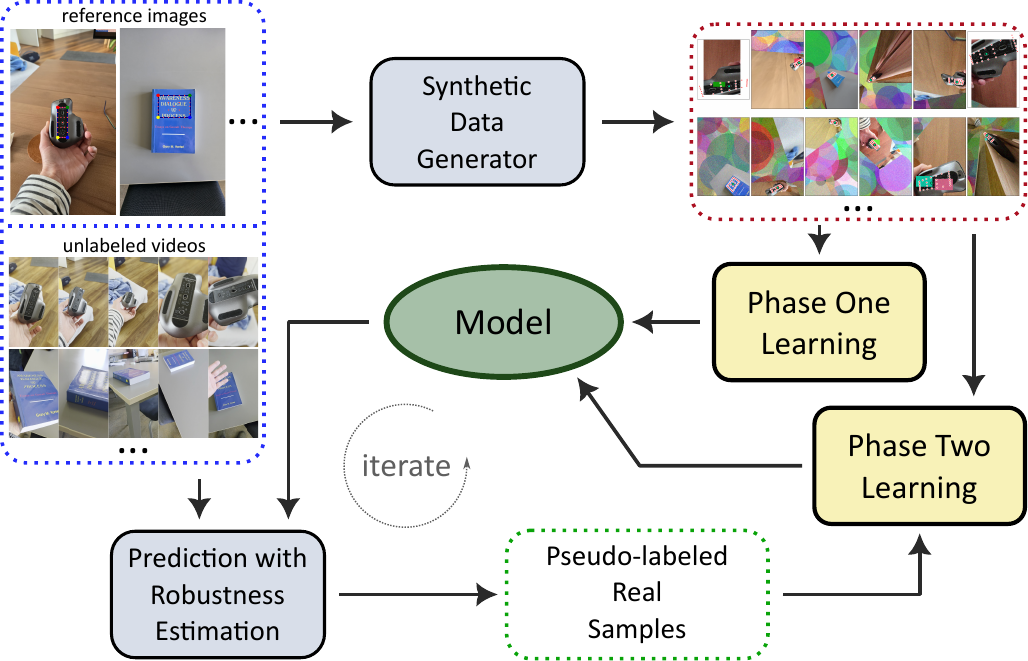}
    \caption{Overview of the homographic navigation framework. Phase One learns an artifact-specific model from a single re\-fe\-rence image using synthetic homographic augmentation. In Phase Two, the model continuously pseudo-labels frames from unlabeled videos and trains on them, enabling self-supervised learning and eventual camera guidance toward a desired view.}
    \label{fig:homonav-framework}
\end{figure}

\subsection{Phase One -- Synthetic Training via Homographic Augmentation}
\label{sec:phase-one}

\begin{figure}
    \centering
    \includegraphics[height=26.2mm]{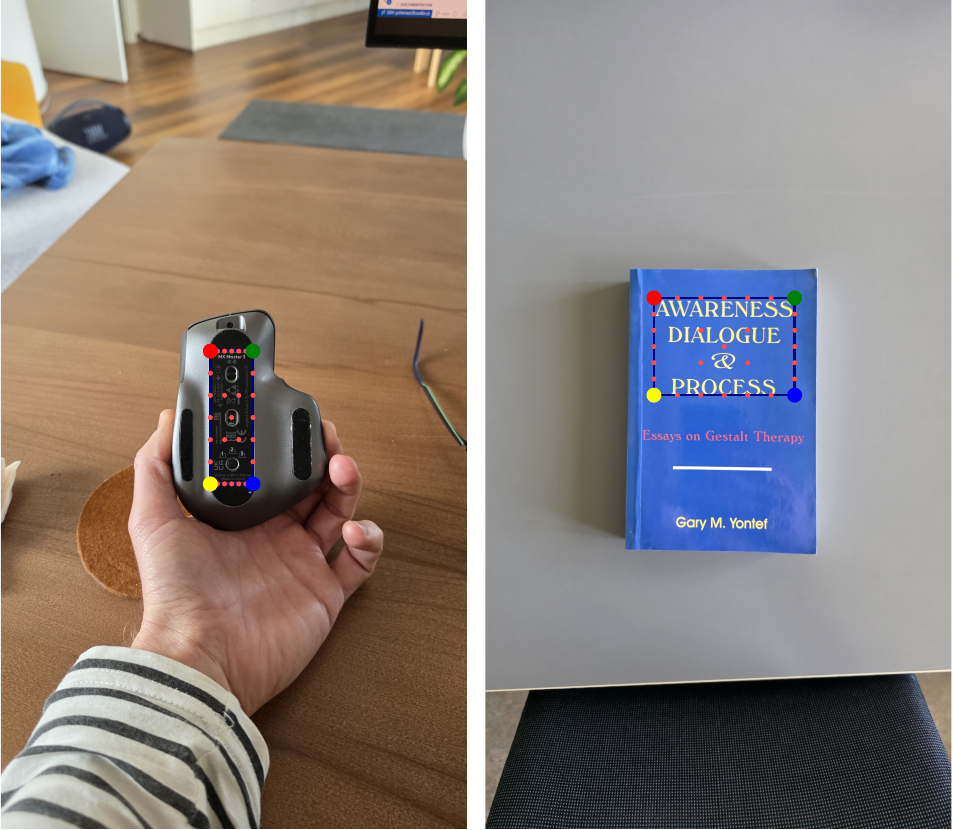}\hfill
    \includegraphics[height=26.2mm]{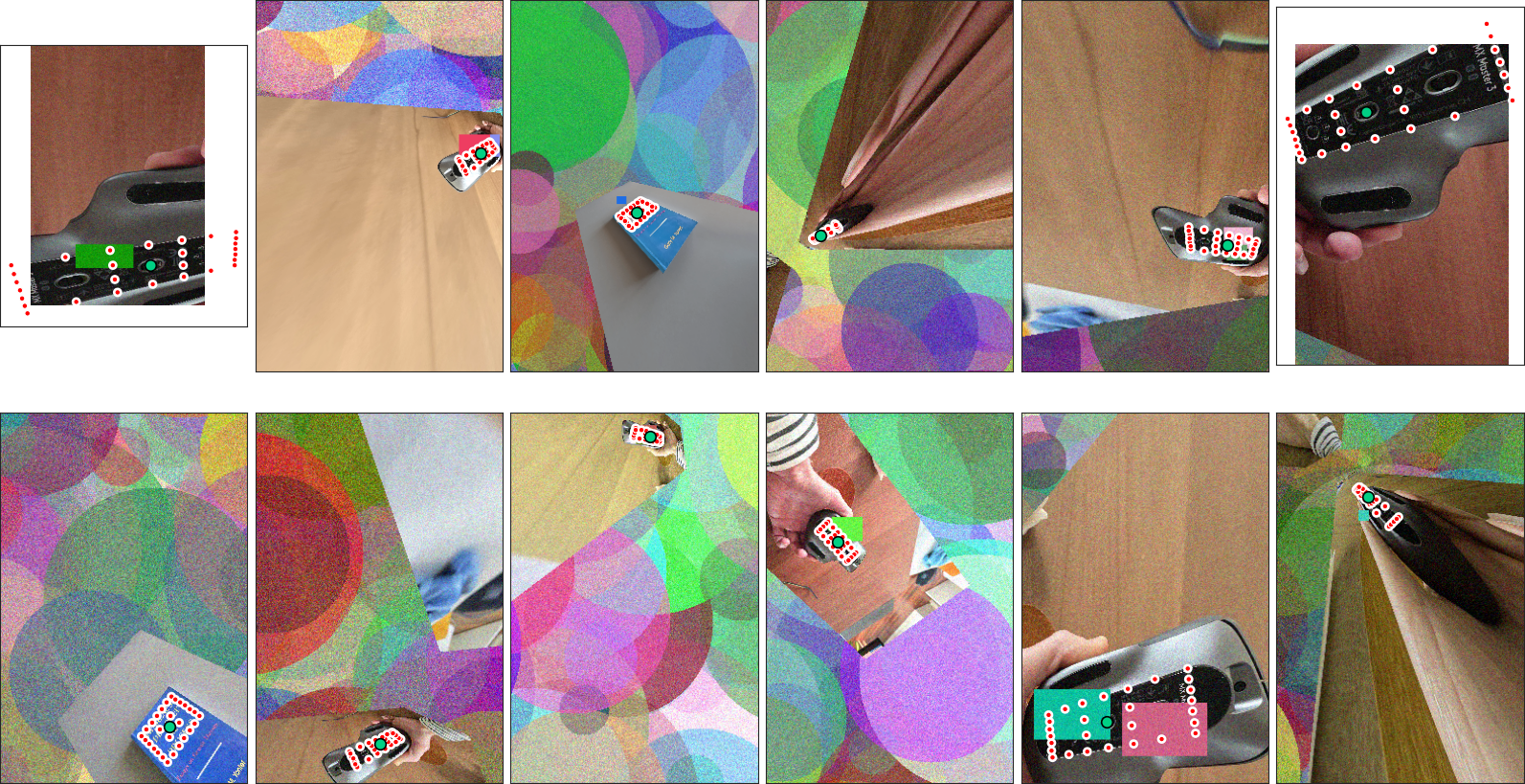}
    \caption{Two examples of artifacts and the generated Phase One training samples. \textbf{left:} Reference images with the defined axis-aligned bounding box and the generated keypoints. \textbf{right:} Examples of generated training samples.  Note that the keypoints can extend beyond the training images.}
    \label{fig:artifacts}
\end{figure}

Given a reference image $I_s$ of an artifact (see \myref{Figure}{fig:artifacts} left for two examples) and a user-defined axis-aligned rectangular region of interest with corners $\mathbf{c}_i$, $i = 1, \dots, 4$, we train on synthetic views generated by planar projective transformations.

For each training sample, a target quadrilateral with corners $\mathbf{d}_i$ is obtained by randomly perturbing the corners of the rectangle and applying a global rotation, scaling, and translation, which varies the viewpoint, orientation, apparent size, and visibility of the region. The homography $\mathbf{H}$ satisfying $\tilde{\mathbf{d}}_i \simeq \mathbf{H}\, \tilde{\mathbf{c}}_i$ (with $\tilde{(\cdot)}$ denoting homogeneous coordinates) is computed, and the target image at the CNN input resolution is rendered by inverse warping, $I_t(\mathbf{x}) = I_s\!\left(\mathbf{H}^{-1} \mathbf{x}\right)$, with interpolation and background com\-po\-si\-ting.

In addition to the corner points, we define a fixed set of canonical keypoints $\mathbf{K}^{\star} \in \mathbb{R}^{K \times 2}$, expressed in a class-specific normalized frame (centered, upright, and at a standard scale) that a fixed similarity $\mathbf{S}$ maps onto the rectangular region. These keypoints are deterministically derived from the bounding box geometry (they happen to include the four corner points) and provide a sparse representation of the planar structure; $K=29$ in the current implementation and in the experiments. For each synthetic sample, the corresponding target keypoints are obtained by applying the same homography:
$\mathbf{K}' = \pi\!\left(\mathbf{H}\,\mathbf{S}\, \tilde{\mathbf{K}}^{\star}\right)$,
where $\pi(\cdot)$ denotes dehomogenization. The transformed keypoints serve as supervised targets for learning.

After warping and compositing, we increase appearance diversity without affecting geometry by applying mild photometric perturbations (contrast and brightness changes, additive Gaussian noise of random intensity) and structured spatial dropout: one or two rectangular regions, sampled with probability $p$ and $p^2$ and sized as fractions of the keypoint extent, are filled with constant values within an extended bounding box around the projected keypoints. Conditioning the masks on the keypoint region encourages robustness to occlusion of the relevant structure.

\subsection{Phase Two -- Learning from Unlabeled Videos}
\label{sec:phase-two}

Phase Two continues the same optimization run, adding pseudo-labeled real frames to the synthetic training data without restarting training. For each artifact class $c$, videos $\mathcal{V}_c$ are available with known video-level class labels but no keypoint annotations. Training begins with synthetic samples alone; after iteration $t_0$, the fraction of pseudo-labeled samples in each batch increases linearly to $\beta$, while synthetic samples remain part of every batch.

The current network $f_\theta$ labels frames sampled from these videos, using the two-pass inference procedure when a focused view can be formed (\myref{Section}{sec:two-pass-inference}). The second pass refines keypoints in a view aligned with the artifact's ca\-no\-ni\-cal layout, and its predictions are mapped back to the ori\-gi\-nal image. Candidate frames are assessed using the planar structure of the artifact: a single homography should relate the predicted keypoints to the canonical layout $\mathbf{K}^{\star}$. Keypoints that are both visible and consistent with this ho\-mo\-gra\-phy are retained; a frame is used when enough keypoints pass this geometric test. The video-level class provides the sample's class label. Examples of accepted frames and their pseudo-labels are shown in \myref{Figure}{fig:self-training-samples}.

\begin{figure}[t]
    \centering
    \includegraphics[width=\linewidth]{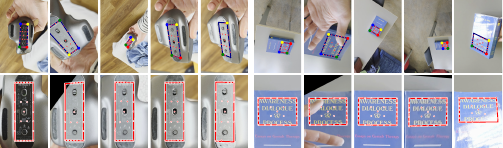}
    \caption{Examples of model-generated pseudo-labels for self-training in Phase Two (same artifacts as in \myref{Figure}{fig:artifacts}).
        \textbf{Top:} Sampled video frames.
        \textbf{Bottom:} Focused views for second-pass inference.
        Overlays show retained pseudo-keypoints.}
    \label{fig:self-training-samples}
\end{figure}

Accepted frames are expanded through geometric and photometric augmentation before they are added to a bounded pool of pseudo-labeled samples. The geometric transformations are applied consistently to images and keypoints, preserving valid supervision. Samples are drawn from the pool for training and eventually replaced with newly labeled examples from the current model. This continual turnover keeps pseudo-labels responsive to model improvements and limits repeated training on any one prediction. Geometrically inconsistent keypoints within an otherwise accepted frame are masked from the loss rather than used as targets.

The heatmap objective remains unchanged (\myref{Section}{sec:heatmap-loss}). Pseudo-keypoints provide Gaussian targets, with geometrically inconsistent or out-of-image points excluded by the validity mask $m_{b,k}$. Their peak scores $q_k$, clipped to $[0,1]$, provide soft per-keypoint weights $w_{b,k}$, while synthetic samples retain unit weights. This lets the model learn from real variation in appearance, illumination, background, and viewpoint without manual keypoint annotation, while using geometric consistency rather than confidence thresholds to select supervision.

\subsection{Model \& Loss: Keypoint Heatmaps Regression}
\label{sec:heatmap-model}

\begin{figure}[t]
    \centering
    \includegraphics[width=\linewidth]{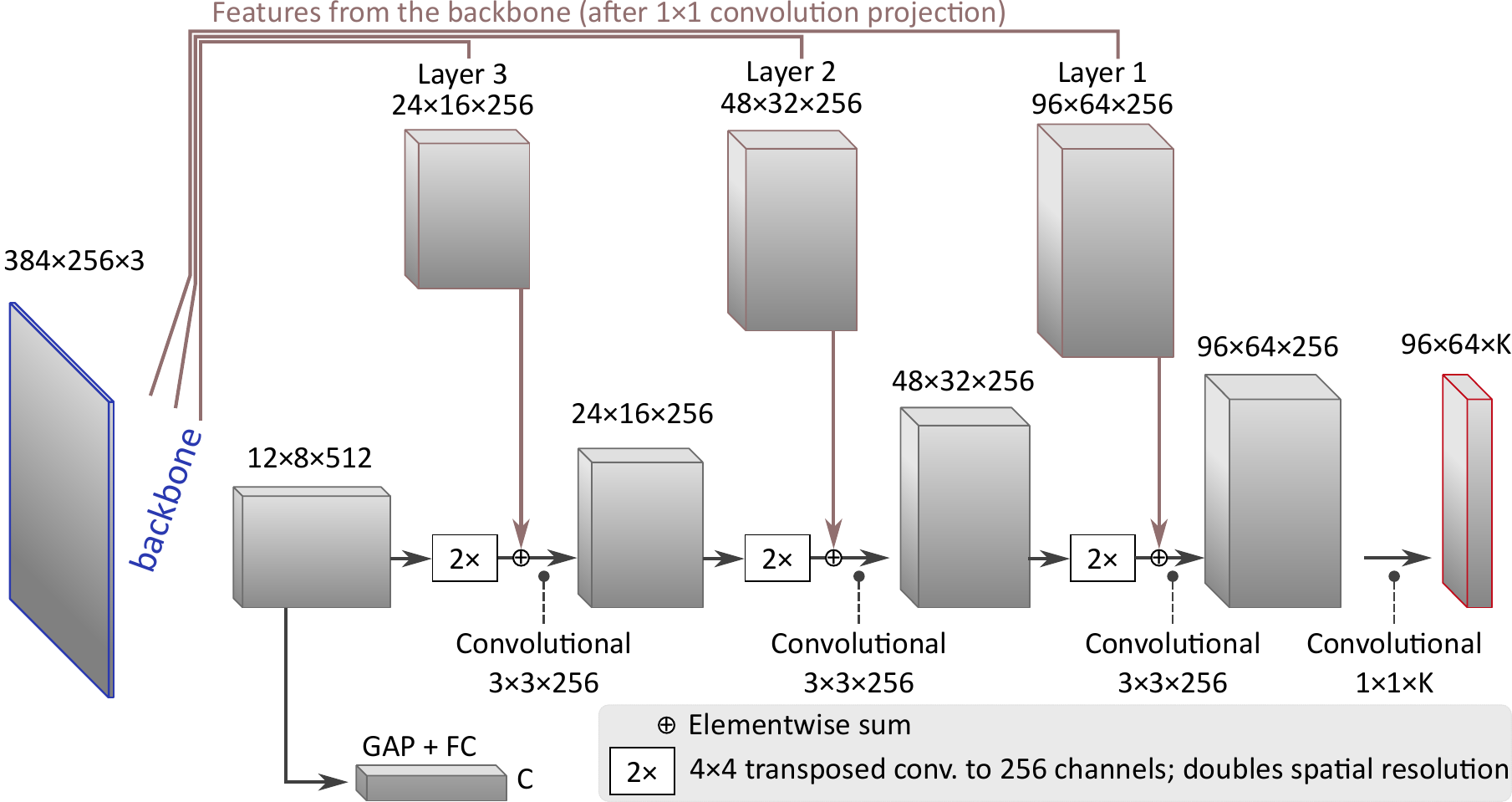}
    \caption{The backbone produces intermediate features at a coarse resolution, which are progressively upsampled~\cite{xiao2018simple}. After each upsampling step, convolutionally projected backbone features at the matching resolution are added elementwise, providing multi-resolution fusion. A final $1\times1$ convolution produces $K$ keypoint heatmaps at $96\times64$ resolution, while a parallel branch predicts class logits from backbone features.}
    \label{fig:heatmap-architecture}
\end{figure}

The heatmap-based model (\myref{Figure}{fig:heatmap-architecture}) follows the design of Xiao \etal~\cite{xiao2018simple}: instead of regressing keypoint offsets re\-la\-tive to the cells of a coarse grid, it predicts a dense score map for each keypoint, whose peak marks the keypoint location. The network maps an input image $X \in \mathbb{R}^{H \times W \times 3}$ ($H \times W = 384 \times 256$ in the current setting) to a stack of $K$ heatmaps $\hat{Y} \in \mathbb{R}^{H/4 \times W/4 \times K}$, \ie $96 \times 64$, and to class lo\-gits $\mathbf{z} \in \mathbb{R}^{C}$, where $C$ is the number of artifact classes. It is composed of a backbone feature extractor (ResNet-18~\cite{he2016deep}, MobileNetV4~\cite{qin2024mobilenetv4}, EfficientFormerV2~\cite{li2023rethinking}, RepViT~\cite{wang2024repvit}), a multi-resolution upsampling decoder, and a light classification head, and produces all outputs in a single forward pass.

The backbone provides feature maps $F_1, \dots, F_4$ at strides $4, 8, 16, 32$; for the given input, the deepest one is $F_4 \in \mathbb{R}^{12 \times 8 \times 512}$. The decoder starts from $D_4 = F_4$ and performs three upsampling steps $l = 3, 2, 1$, each of which doubles the spatial resolution and fuses the result with the backbone features of the matching scale, $D_l = \phi_l\big(U_l(D_{l+1}) + P_l(F_l)\big)$. Here, $U_l$ is a $4 \times 4$ transposed convolution with stride $2$ to $256$ channels (followed by batch normalization and ReLU), $P_l$ is a $1 \times 1$ convolution projecting $F_l$ to the same $256$ channels, and $\phi_l$ is a $3 \times 3$ convolutional fusion block. The upsampled features carry high-level information but are spatially coarse, while the early backbone features are less abstract but preserve fine spatial detail; adding them together combines both. Without these added backbone features, the decoder is identical to that of Xiao \etal~\cite{xiao2018simple}. A final $1 \times 1$ convolution maps $D_1 \in \mathbb{R}^{96 \times 64 \times 256}$ to the heatmaps $\hat{Y}$, with channel $\hat{Y}_k$ corresponding to the $k$-th canonical keypoint. No sigmoid or softmax is applied; the heatmaps are raw scores regressed directly against Gaussian targets.

The classification head operates on the deepest features only: global average pooling followed by a fully connected layer yields $\mathbf{z} = \mathbf{W}_c\, \mathrm{GAP}(F_4) + \mathbf{b}_c$, so the artifact class is predicted in parallel with, and independently of, the decoder. At inference, keypoint $k$ is located at the maximum of $\hat{Y}_k$, refined to sub-pixel precision by fitting a quadratic to $\log \hat{Y}_k$ in the $3 \times 3$ neighborhood of the peak~\cite{zhang2020distribution} (the discrete maximum is kept where the fit is not valid), and rescaled to image coordinates. The raw peak value $q_k = \max_{\mathbf{u}} \hat{Y}_k(\mathbf{u})$ serves as an uncalibrated keypoint confidence.

\subsubsection{Loss Function}
\label{sec:heatmap-loss}

The supervision is derived from the target keypoints $\mathbf{K}'$ produced by the homographic augmentation. For sample $b$, keypoint $k$ is rescaled to the heatmap grid, $\mathbf{p}_{b,k} = \mathbf{k}'_{b,k} / s$ with stride $s = 4$, and its target heatmap is a Gaussian $Y_{b,k}(\mathbf{u}) = \exp\!\big(-\|\mathbf{u} - \mathbf{p}_{b,k}\|^2 / 2\sigma^2\big)$ over the heatmap pixels $\mathbf{u}$, with $\sigma = 2$ heatmap pixels. Keypoints that fall outside the image (which is frequent, see \myref{Figure}{fig:artifacts}) cannot be represented by a heatmap; they are marked invalid by an indicator $m_{b,k} \in \{0, 1\}$ and excluded from supervision. The total loss is given by
\begin{equation}
\mathcal{L} = \frac{\sum_{b,k} m_{b,k}\, w_{b,k}\, \ell\big(\hat{Y}_{b,k}, Y_{b,k}\big)}{\sum_{b,k} m_{b,k}}
+ \lambda_{\mathrm{cls}} \mathcal{L}_{\mathrm{cls}},
\end{equation}
where $w_{b,k} \geq 0$ are optional per-keypoint weights ($w_{b,k} = 1$ by default) and $\lambda_{\mathrm{cls}}$ controls the relative contribution of the classification term.

\paragraph{Loss Components}
\textbf{Heatmap error} $\ell$ is a per-pixel error averaged over all $H/4 \times W/4$ heatmap pixels. We use the Adaptive Wing loss~\cite{wang2019adaptive}, which for a pixel with prediction error $e = |\hat{y} - y|$ and target value $y$ is $\omega \ln\!\big(1 + (e/\epsilon)^{\alpha - y}\big)$ for $e < \theta$, continued linearly (with matching value and slope) for $e \geq \theta$. Since the exponent $\alpha - y$ depends on the target, the loss is nearly quadratic on the background ($y \approx 0$), tolerating small residual responses, while near the Gaussian peaks ($y \approx 1$) it keeps a large gradient even for small errors, which sharpens localization. We use $\alpha = 2.1$, $\omega = 14$, $\epsilon = 1$, $\theta = 0.5$.
\textbf{Classification} $\mathcal{L}_{\mathrm{cls}}$ is a cross-entropy over $C$ classes applied to $\mathbf{z}$.

\subsection{Inference in Two Passes and Stable Warp Training}
\label{sec:two-pass-inference}

\begin{figure}[t]
    \centering
    \includegraphics[width=0.241\linewidth]{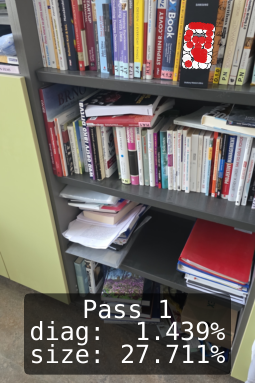}\,%
    \includegraphics[width=0.241\linewidth]{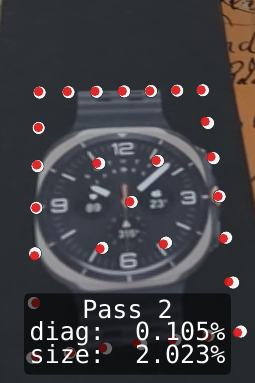}\hfill
    \includegraphics[width=0.241\linewidth]{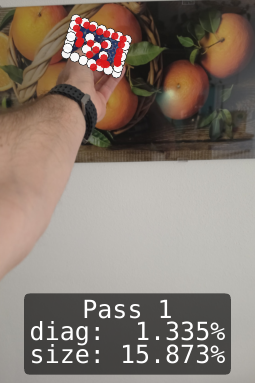}\,%
    \includegraphics[width=0.241\linewidth]{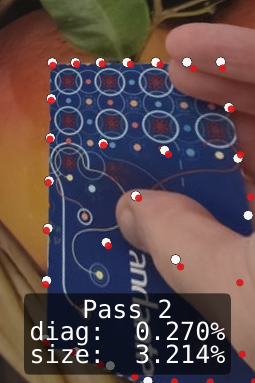}%
    \caption{Two-pass inference. Pass~1 localizes coarsely; pass~2 refines on the target region. Red/white markers: predicted/ground-truth keypoints; \emph{diag}, \emph{size}: normalized errors.}
    \label{fig:two-passes}
\end{figure}

To preserve geometric precision under a fixed input re\-so\-lu\-tion, inference is performed in two passes (\myref{Figure}{fig:two-passes}). A global pass processes a resized full image $I_1=\mathcal{P}_1(I)$ and yields coarse predictions
$(\hat{\mathbf{K}}_1,\hat{c}_1)=f_\theta(I_1)$.
These are used to define a focus transform that re-samples directly from the original high-resolution image,
\begin{equation}
I_2=\mathcal{P}_2(I;\hat{\mathbf{K}}_1,\mathbf{K}^{\star},m).
\end{equation}
Here, $\mathbf{K}^{\star}$ are the canonical keypoints in their normalized frame (\myref{Section}{sec:phase-one}), with each index corresponding to a consistent semantic location, and $m$ is a margin parameter controlling the spatial extent of the focus region, i.e., how much the region inferred from $\hat{\mathbf{K}}_1$ is expanded before warping. The transform $\mathcal{P}_2$ maps the coarse prediction $\hat{\mathbf{K}}_1$ toward this canonical layout.

A second forward pass produces refined keypoints $(\hat{\mathbf{K}}_2,\hat{c}_2)=f_\theta(I_2)$, and final geometry is estimated as $\hat{\mathbf{H}}=\mathrm{Homography}\big(\mathcal{P}_2^{-1}(\hat{\mathbf{K}}_2),\mathbf{K}^{\star}\big)$, where $\mathcal{P}_2^{-1}$ maps the refined keypoints back to the coordinates of $I$. This decomposition separates coarse discovery from fine localization, while avoiding loss of detail by re-sampling from $I$.

In the evaluation below, both passes are always executed and reported. In practical deployment (e.g., mobile AR), the system operates in a tracking regime: once the target is detected by the first pass, subsequent frames are processed only via the focused second-pass transformation centered at the previously estimated location. This exploits temporal continuity, as camera motion is typically smooth. If confidence drops (target lost), the system falls back to the global first pass to reinitialize. Thus, the model is not exe\-cu\-ted twice per frame in steady-state operation. A pilot smartphone implementation of this regime runs the evalu\-a\-ted model in real time (Samsung Galaxy S26 Ultra SM-S948B/DS, 25--30 FPS; screencast in \myref{Appendix}{sec:supplementary-videos}).

To support both regimes with a single model, we introduce \emph{Stable Warp} training. Each training sample is ge\-ne\-ra\-ted either by a wide-range augmentation $\mathcal{A}_{\text{wild}}$ or by a near-canonical augmentation $\mathcal{A}_{\text{stable}}$, with probabilities $1-\rho$ and $\rho$, respectively. The former ensures robustness for global discovery (pass 1), while the latter concentrates training signal in the high-precision regime induced by focused re-sampling (pass 2). This alignment enables a single network to operate effectively both in full-image search and in lo\-ca\-lized tracking, improving keypoint accuracy and homography estimation without increasing practical inference cost.

\section{Experiments and Results}

\subsection{Training Details}

The main model is trained in a multi-class setting for $30{,}000$ iterations with batch size $56$ using Adam. Different learning rates are used for parameter groups ($10^{-4}$ for the backbone, $10^{-3}$ for the remaining layers), with a short linear warmup followed by cosine annealing to zero. We use $\rho=0.3$, $\lambda_{\mathrm{cls}}=10^{-3}$, $t_0=10{,}000$, $\beta=0.5$, $m=0.1$ for pseudo-label generation, and $m=0.2$ for evaluation. The training on NVIDIA RTX A5000 with 24\,GB memory takes appro\-xi\-ma\-tely $4$ hours.

\subsection{Datasets: Real and Real Augmented}

We evaluate on two complementary datasets built over the same set of $23$ artifact classes, each defined by one reference image and its canonical coordinate frame; both provide a ground-truth homography for every image. \textbf{Real} contains $280$ manually annotated smartphone images captured under unconstrained conditions (cluttered backgrounds, varying lighting, viewpoint, and scale), with high-resolution frames.  Multiple human annotators manually established the best-fitting homography for each image, and these were ave\-raged to obtain the ground truth. The test photos were captured separately from the videos used in Phase Two, so the two sets are disjoint. \textbf{Real Augmented} consists of $2000$ ima\-ges generated by applying additional homographic perturbations to the real captures while preserving photorealistic appearance, with analytically propagated annotations. The datasets, together with the evaluation protocol and code, will be made publicly available upon publication.

\subsection{Evaluation Methodology}
\label{sec:eval-method}

All methods are evaluated using a common geometric protocol, ensuring direct comparability across HomoNav variants and baselines; in all cases, the homography is estimated from correspondences by RANSAC~\cite{fischler1981ransac}. Each sample provides an image $I$ and a ground-truth homography $\mathbf{H}^{\mathrm{gt}}_{I\rightarrow C}$ mapping image coordinates to the canonical frame defined by reference keypoints.

\paragraph{HomoNav evaluation.}
For each image, both inference passes (\myref{Section}{sec:two-pass-inference}) are executed:
\begin{equation}
(\hat{\mathbf{K}}_1,\hat c_1)=f_\theta(\mathcal P_1(I)),\quad
(\hat{\mathbf{K}}_2,\hat c_2)=f_\theta(\mathcal P_2(I;\hat{\mathbf{K}}_1,\mathbf{K}^\star,m)).
\end{equation}
Predicted keypoints are converted to homographies via robust estimation,
\begin{equation}
\hat{\mathbf H}^{(p)}_{I\rightarrow C}=\mathrm{Homography}\big(\mathcal P_p^{-1}(\hat{\mathbf K}_p),\mathbf K^\star\big),\quad p\in\{1,2\},
\end{equation}
where $\mathcal P_p^{-1}$ maps the predictions back to the original image, and both pass-1 and pass-2 results are reported.

\paragraph{Baseline evaluation.}
Baseline matchers estimate a homography in the high-resolution original image domain, which is composed with the known target-to-canonical transform to obtain $\hat{\mathbf H}_{I\rightarrow C}$. Failures to estimate a ho\-mo\-gra\-phy are treated as missing values.

\paragraph{Geometric error metric.}
Accuracy is measured by comparing canonical reprojections. Let $\{\mathbf q_j\}_{j=1}^4$ be four fixed canonical reference points (in the canonical space of $\mathbf{K}^{\star}$). Using inverse homographies,
\begin{equation}
  \hat{\mathbf x}_j = \pi(\hat{\mathbf H}^{-1}_{I\rightarrow C}\tilde{\mathbf q}_j),\quad
  \mathbf x^{\mathrm{gt}}_j = \pi((\mathbf H^{\mathrm{gt}}_{I\rightarrow C})^{-1}\tilde{\mathbf q}_j),
\end{equation}
where $\pi(\cdot)$ denotes dehomogenization, we define a single RMSE-style aggregate pixel error
\begin{equation}
  E_{\mathrm{px}} = \sqrt{\frac{1}{4}\sum_{j=1}^{4}\|\hat{\mathbf x}_j-\mathbf x^{\mathrm{gt}}_j\|_2^2}.
\end{equation}

\paragraph{Normalized error measures.}
To account for scale, we report two normalized errors:
\begin{equation}
  E_{\mathrm{diag}} = 100 \frac{E_{\mathrm{px}}}{\sqrt{W^2+H^2}},\qquad
  E_{\mathrm{size}} = 100 \frac{E_{\mathrm{px}}}{\sqrt{A_{\mathrm{gt}}}},
\end{equation}
where $(W,H)$ is image size and $A_{\mathrm{gt}}$ is the area of the ground-truth projected quadrilateral. The former reflects error relative to image extent, while the latter normalizes by object scale. Reporting both prevents bias toward either large or small targets. Results are shown as cumulative error curves (ECDF, the fraction of images with error below a threshold) and summarized by nAUC, the area under the ECDF on $[0, 25]\,\%$, normalized to $100$.

\subsection{Comparison with Standard Baselines: Sparse and Dense Matchers}

\begin{figure}
    \centering
    \includegraphics[width=\linewidth]{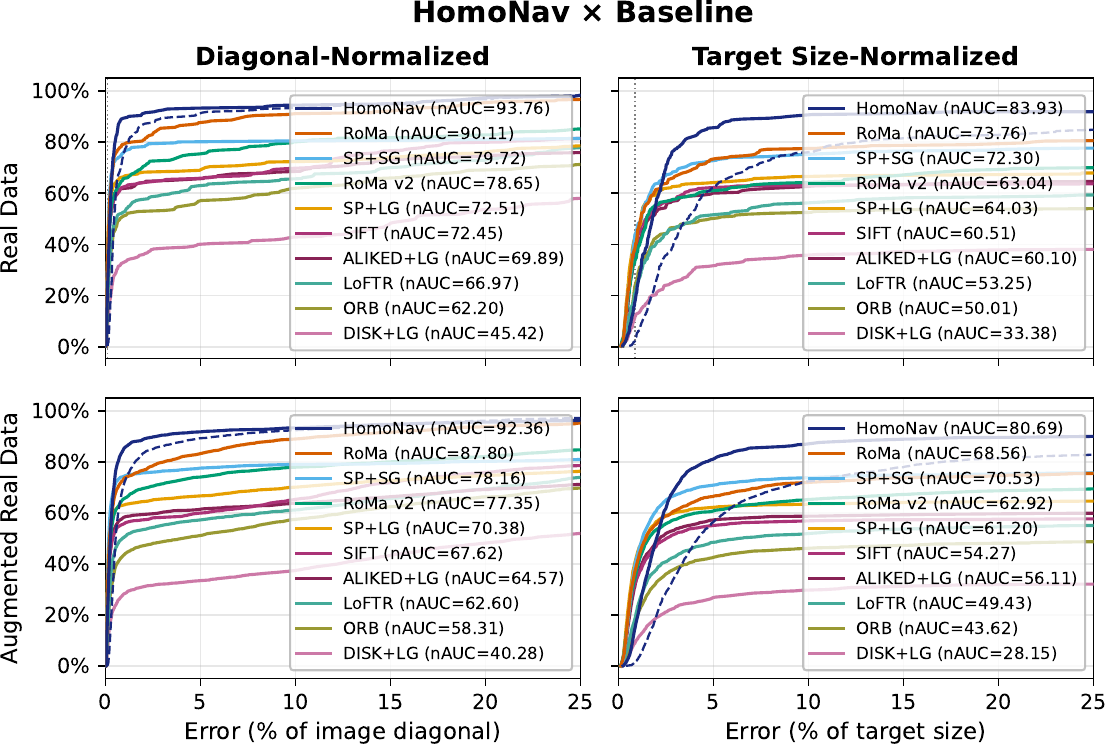}
    \caption{Comparison of HomoNav with baseline matchers using cumulative error curves. Solid lines denote pass~2 and dashed lines pass~1 of HomoNav (\myref{Section}{sec:two-pass-inference}). Note that the baselines ope\-rate with known artifact identity, high-resolution templates, and (except SIFT and ORB) eight-rotation test-time augmentation, whereas HomoNav jointly recognizes and localizes all artifacts from downscaled inputs. The dotted vertical line marks the annotation noise floor, estimated from annotator disagreement.}
    \label{fig:plot-baseline}
\end{figure}

\myref{Figure}{fig:plot-baseline} compares HomoNav with SIFT~\cite{lowe2004sift}, ORB~\cite{rublee2011orb}, SuperPoint~\cite{detone2018superpoint} with SuperGlue~\cite{sarlin2020superglue} (SP+SG) or LightGlue~\cite{lindenberger2023lightglue} (SP+LG), ALIKED~\cite{zhao2023aliked} and DISK~\cite{tyszkiewicz2020disk} with LightGlue, LoFTR~\cite{sun2021loftr}, RoMa~\cite{edstedt2024roma}, and RoMa~v2~\cite{edstedt2025romav2harderbetter}.
The learned matchers are not rotation invariant, so each image is matched at eight rotations and the one with the most RANSAC inliers is kept.
We report our default variant: the heatmap model (\myref{Section}{sec:heatmap-model}) with RepViT-M1.5~\cite{wang2024repvit}.
Re-sampling from the original resolution in pass~2 (solid) clearly improves over pass~1 (dashed).

The comparison is not like-for-like: the baselines ope\-rate in a template-matching setting, with the artifact identity known and at the full resolution of the test images ($\sim$6\,MP smartphone photos), whereas HomoNav jointly recognizes and localizes all artifacts from strongly downscaled inputs, trading precision for efficiency.
Still, HomoNav achieves the highest nAUC in all four settings, \eg 93.8 vs.\ 90.1 (diagonal) and 83.9 vs.\ 73.8 (target size) on real data against the strongest baseline, RoMa.
Much of this advantage is robustness: most baseline curves level off well below HomoNav.
Recognition itself is not a limiting factor: whenever the artifact is at least roughly localized ($E_{\mathrm{size}} < 25\%$), the predicted class $\hat c_2$ is always correct, so misclassifications occur only among gross localization failures.
The precision trade-off shows at the strictest target-size thresholds (below about 3\%), where several baselines lead.
The effect comes from small targets: a few pixels of error in the downscaled input are already a large fraction of a small artifact's size, while full-resolution matching keeps it small.

\subsection{Different Backbones}

\begin{figure}
    \centering
    \includegraphics[width=\linewidth]{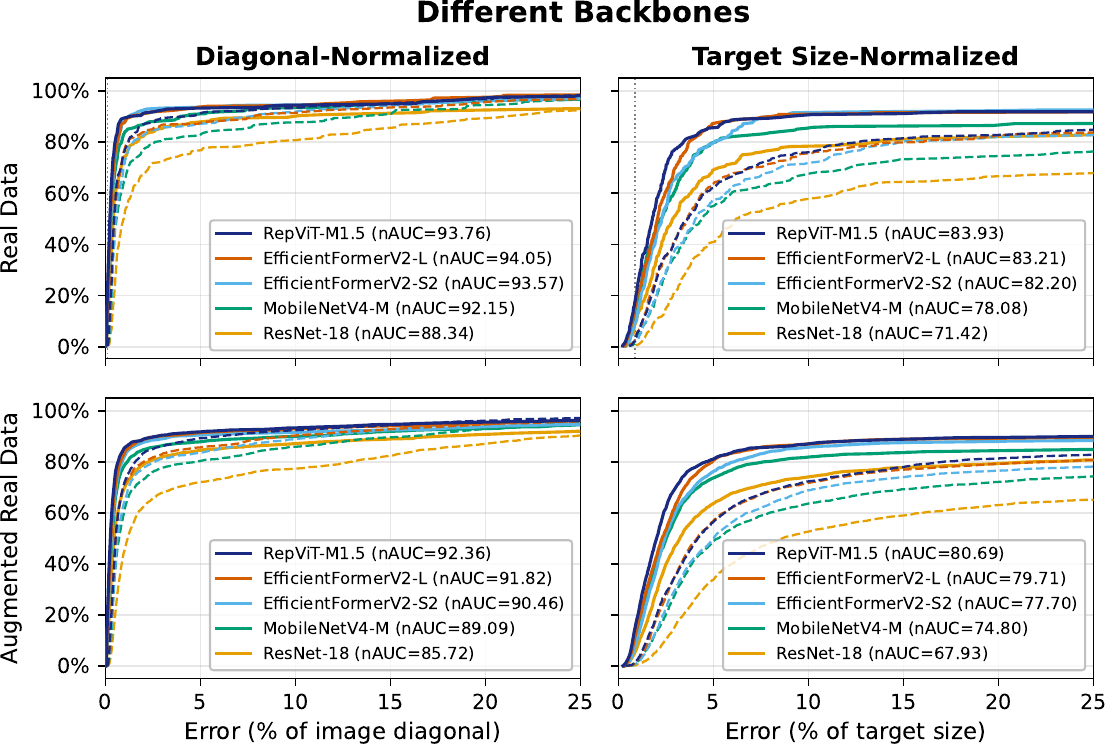}
    \caption{Comparison of different backbones for HomoNav (heatmap model) using cumulative error curves. Solid lines denote pass~2 and dashed lines pass~1 (\myref{Section}{sec:two-pass-inference}); nAUC values in the legends refer to pass~2.}
    \label{fig:plot-backbones}
\end{figure}

\myref{Figure}{fig:plot-backbones} compares five backbones within the heatmap model: RepViT-M1.5~\cite{wang2024repvit} (11.7 GMACs), EfficientFormerV2-L (12.3) and -S2 (9.6)~\cite{li2023rethinking}, MobileNetV4-M~\cite{qin2024mobilenetv4} (9.0), and ResNet-18~\cite{he2016deep} (10.8).
RepViT-M1.5 is the most accurate in three of the four settings and remains our default choice.
EfficientFormerV2-L performs on par (slightly ahead on real data under diagonal normalization), but at a higher computational cost; the smaller EfficientFormerV2-S2 trails closely behind.
ResNet-18 lags behind all other backbones, while MobileNetV4-M lies in between and is a candidate for the most constrained deployments, although RepViT-M1.5 is not much more demanding.
The differences are more pronounced under target-size normalization (\eg 83.9 vs.\ 71.4 nAUC for RepViT-M1.5 and ResNet-18), \ie small targets benefit most from a stronger backbone.
The backbone matters even more in pass~1: the dashed curves of the weaker backbones fall well behind, and the refinement pass recovers a large part of this gap.

\subsection{Model Architectures: YOLO, Heatmaps, and Multi-Resolution Necks}
\label{sec:architectures}

\begin{figure}
    \centering
    \includegraphics[width=\linewidth]{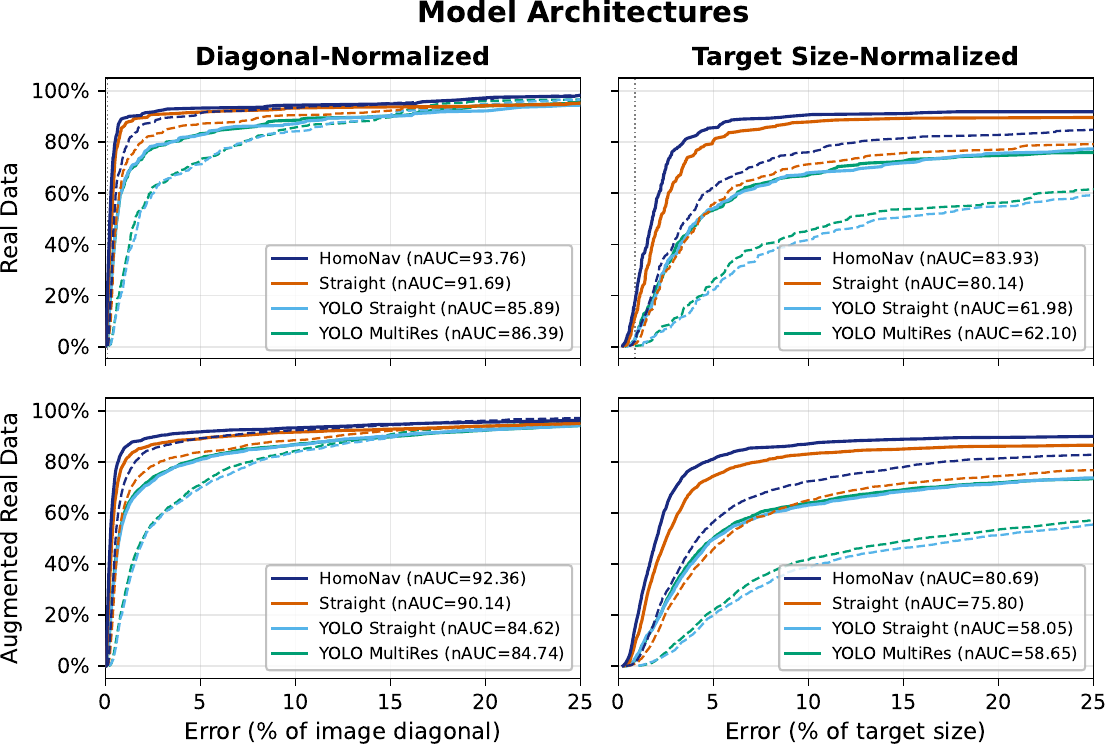}
    \caption{Comparison of different model architectures for HomoNav using cumulative error curves (RepViT-M1.5 backbone). \emph{HomoNav}: heatmap model; \emph{Straight}: heatmap model without the multi-resolution lateral connections; \emph{YOLO Straight} and \emph{YOLO MultiRes}: YOLO-style model without and with the multi-resolution neck branch.}
    \label{fig:plot-architectures}
\end{figure}

As an alternative to the heatmap model, we implemented a single-shot YOLO-style model~\cite{redmon2016yolo} (\myref{Appendix}{sec:yolo-model}) inspired by Tekin \etal~\cite{tekin2018seamless}, which predicts objectness, class logits, and cell-relative offsets of all keypoints on a coarse $12 \times 8$ grid; its optional multi-resolution neck branch (\emph{MultiRes}) adds detail from higher-resolution backbone features via pixel unshuffle.
\myref{Figure}{fig:plot-architectures} compares this model with the heatmap model (\myref{Section}{sec:heatmap-model}), each with and without its multi-resolution component. With RepViT-M1.5, the Straight heatmap, YOLO Straight, and YOLO MultiRes variants require 6.8, 6.9, and 7.1 GMACs per forward pass, respectively.
Based on~\cite{tekin2018seamless}, we expected the YOLO-style model to be competitive, yet the heatmap model outperforms it by a wide margin, most vi\-si\-bly under target-size normalization.
The curves converge at large error thresholds under diagonal normalization, so the gap is mostly in localization precision rather than in de\-tec\-ting the artifacts at all.
For the heatmap model, the lateral connections that fuse backbone features at matching resolutions (\myref{Figure}{fig:heatmap-architecture}) clearly pay off: removing them (\emph{Straight}) costs 2.1 nAUC points with diagonal normalization and 3.8 points with target-size normalization on real data, again pointing to the importance of fine spatial detail for small targets.
For the YOLO-style model, in contrast, the multi-resolution neck branch brings only a negligible gain (at most 0.6 nAUC points).

\subsection{Phase One and Two Training}

\begin{figure}
    \centering
    \includegraphics[width=\linewidth]{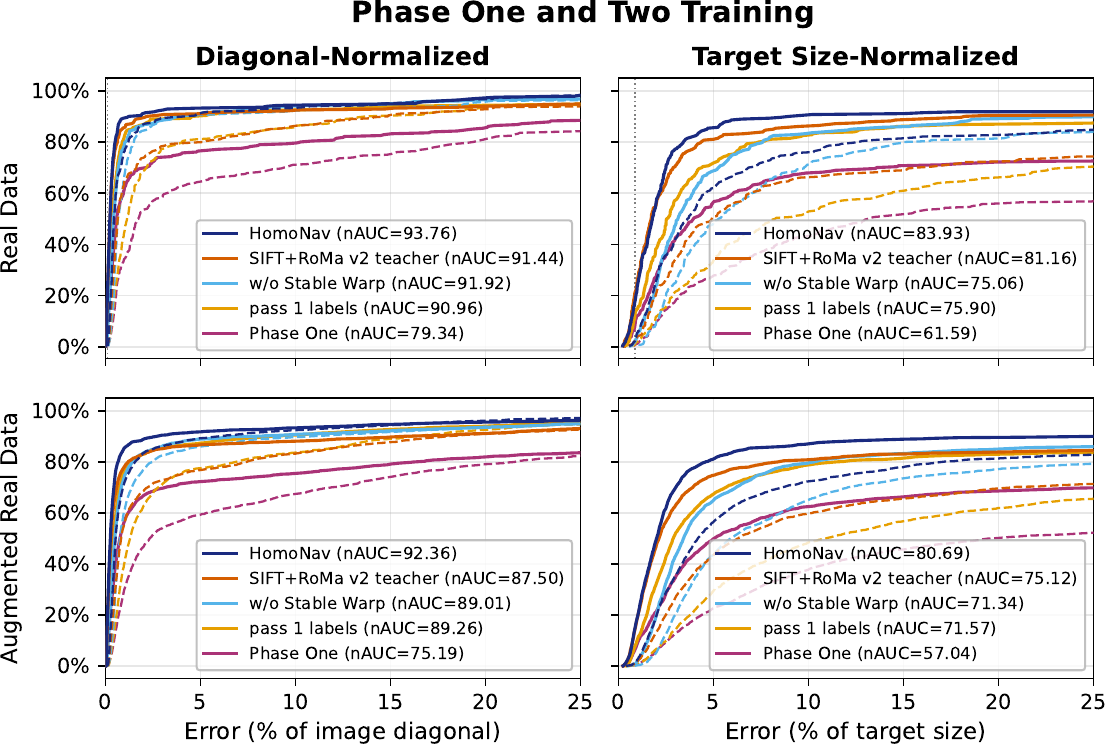}
    \caption{Comparison of Phase One and Phase Two training for HomoNav using cumulative error curves. \emph{Phase One}: synthetic training only; \emph{SIFT+RoMa v2 teacher}: Phase Two with pseudo-labels from the matcher teacher (SIFT with RoMa~v2 fallback) instead of self-labeling; \emph{pass 1 labels}: self-labeling from pass~1 only; \emph{w/o Stable Warp}: full Phase Two without Stable Warp.}
    \label{fig:plot-phase-one-two}
\end{figure}

\myref{Figure}{fig:plot-phase-one-two} evaluates the training procedure.
As expected, the model trained only on synthetic data (Phase One, \myref{Section}{sec:phase-one}) is weak on real images; its curves also level off well below the others under diagonal normalization, \ie it misses a part of the artifacts entirely.
To assess self-labeling in Phase Two (\myref{Section}{sec:phase-two}), we replace the model's own pseudo-labels with those of an external matcher teacher, keeping the rest of the training unchanged: full-resolution SIFT matching against the reference image, which is very accurate when it succeeds, with RoMa~v2 as a fallback where SIFT fails.
Self-labeling, where the initially weaker model acts as its own teacher and improves by bootstrapping, is clearly better (83.9 vs.\ 81.2 nAUC on real data with target-size normalization) and needs no external matcher; the teacher-supervised model is precise but levels off lower, as it inherits the matcher's failures.
The bootstrapping strongly relies on two-pass inference during pseudo-labeling: when only pass-1 predictions are used as pseudo-labels (\emph{pass 1 labels}), the target-size nAUC drops from 83.9 to 75.9.
Finally, disabling Stable Warp training (\myref{Section}{sec:two-pass-inference}) notably hurts performance (75.1 vs.\ 83.9), most visibly at strict error thresholds, which is exactly the high-precision regime that Stable Warp targets.

\section{Conclusion}

We introduced homographic navigation, a geometry-driven framework that enables joint recognition and precise planar alignment from minimal supervision. Learning starts from a single annotated reference image per artifact: Phase One trains on synthetic homographic augmentations of it, and Phase Two lets the model teach itself on unlabeled real videos, keeping only pseudo-labels that pass geometric self-consistency checks. The Phase One model alone already surpasses classical matchers but trails the strongest learned ones; self-training on real data lifts it above all evaluated sparse and dense matchers, without any additional annotation. A key element is the two-pass inference: a coarse global pass followed by a focused pass that re-samples the target region from the original-resolution image, which substantially improves precision. Its effectiveness relies on the Stable Warp training strategy, which aligns training conditions with the focused inference regime of the second pass.

Our experiments show that a finer spatial resolution of the model offers a substantial gain in precision (\myref{Appendix}{sec:larger-input-output}); future work will therefore address lightweight models that operate at a finer level of detail while remaining suitable for mobile deployment. The current model already runs smoothly on a smartphone (\myref{Appendix}{sec:supplementary-videos}), which allows us to explore the design of the guidance feedback itself and to user-test an AR-based interface for homographic navigation. We also plan to extend training, especially on unlabeled videos, towards severe occlusions, so that the model predicts the target location even when the target faces away from the camera or is fully occluded (\myref{Figure}{fig:motivation}). A particularly open direction is rapid enrollment of new artifacts: a foundation model trained on a large and diverse set of artifacts, adapted to a new one within seconds, possibly directly on a smartphone. This will likely require architectural changes and different learning schemes; we see HomoNav as a starting point that motivates this research.

\section*{LLM Usage Statement}

This work was conducted under the authors' direction. OpenAI Codex and Anthropic Claude provided assistance with manuscript drafting and editing, related-work discussion, and implementation and experimental workflows, including data processing, analysis, and figure preparation. The authors reviewed and verified the tool-generated material and take full responsibility for the methods, results, and conclusions.

{
    \small
    \bibliographystyle{ieeenat_fullname}
    \bibliography{bibliography}
}

\clearpage
\appendix
\pdfbookmark[0]{Supplementary Material}{supplementary}
\maketitlesupplementary

\section{YOLO-Style Model}
\label{sec:yolo-model}

The YOLO-style model (\myref{Figure}{fig:cnn-architecture}) evaluated in the main paper as an alternative to the heatmap model follows a single-shot convolutional architecture inspired by Tekin \etal~\cite{tekin2018seamless} that maps an input image $X \in \mathbb{R}^{H \times W \times 3}$ to a dense prediction grid of geometric and semantic outputs. In the current setting, the input resolution is $H \times W = 384 \times 256$, re\-sul\-ting in a grid of size $G_h \times G_w = 12 \times 8$. The network is composed of a backbone feature extractor (ResNet-18~\cite{he2016deep}, MobileNetV4~\cite{qin2024mobilenetv4}, EfficientFormerV2~\cite{li2023rethinking}, RepViT~\cite{wang2024repvit}), a multi-resolution neck, and a convolutional prediction head, and produces all outputs in a single forward pass.

The backbone is used to extract feature maps at a selected spatial resolution (currently $F \in \mathbb{R}^{24 \times 16 \times C}$). The neck's main branch applies spatial downsampling followed by a sequence of convolutional transformations,
producing a feature map at resolution $G_h \times G_w$ with high channel capacity. In parallel, a side branch (\emph{MultiRes} in the experiments) applies a $1\times1$ convolution that compresses the channel dimension of $F$ and applies a pixel unshuffle operation. The resulting tensors are concatenated along the channel dimension, yielding a representation that jointly captures coarse semantic structure and fine spatial detail.

The prediction head consists of a small stack of $3\times3$ convolutional layers followed by a $1\times1$ projection to the final output tensor
$Y \in \mathbb{R}^{G_h \times G_w \times (2 + 3K + C)}$,
where $K$ is the number of keypoints and $C$ is the number of artifact classes ($C=23$ in the experiments). For each grid cell, the output encodes an objectness score, a sample-level confidence, and for each keypoint a triplet $(\Delta x, \Delta y, q)$ corresponding to a cell-relative offset and confidence, together with class logits.

\begin{figure}
    \centering
    \includegraphics[width=\linewidth]{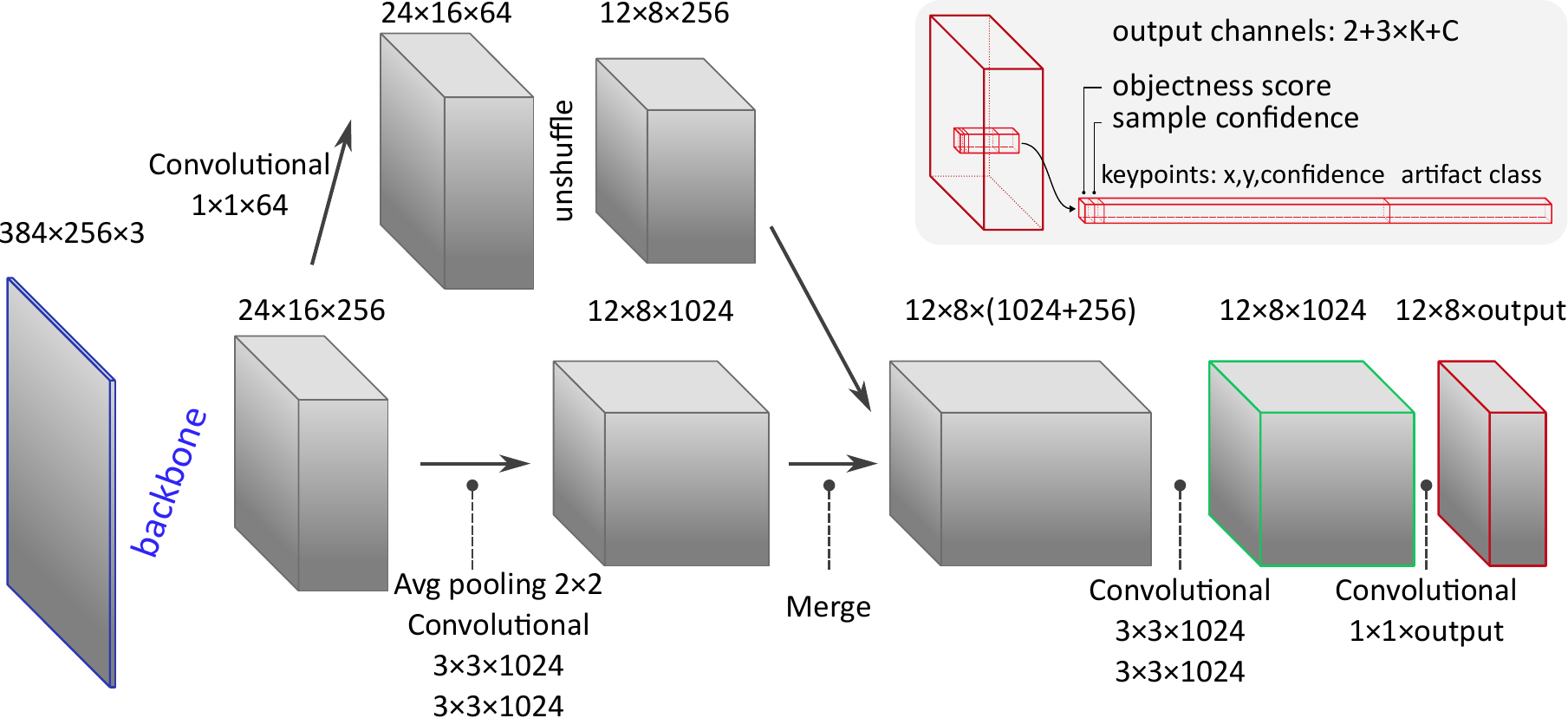}
    \caption{
        The backbone produces intermediate features at $24 \times 16$ resolution, which are processed by the multi-resolution neck \cite{tekin2018seamless} consisting of a main branch and a parallel detail-preserving branch based on channel compression and pixel unshuffle. The fused representation is mapped to a dense $G_h \times G_w$ prediction grid encoding objectness, per-keypoint offsets and confidences, sample confidence, and class logits.}
    \label{fig:cnn-architecture}
\end{figure}

\subsection{Loss Function}
\label{sec:loss}

The model is trained using a composite loss that supervises multiple complementary objectives on the output grid of size $G_h \times G_w$. Each grid cell predicts objectness, keypoint offsets, confidence estimates, and class logits. Let $\mathcal{S}$ denote the set of supervised cells associated with a target sample, defined by the cell containing the object centroid (\emph{responsible cell}) and its \emph{neighborhood} (4- or 8-connected). The total loss is given by
\begin{equation}
\mathcal{L} = \mathcal{L}_{\mathrm{obj}}
+ \lambda_{\mathrm{off}} \mathcal{L}_{\mathrm{offset}}
+ \mathcal{L}_{\mathrm{cls}}
+ \lambda_{\mathrm{kp}} \mathcal{L}_{\mathrm{kp\text{-}conf}}
+ \lambda_{\mathrm{s}} \mathcal{L}_{\mathrm{sample\text{-}conf}},
\end{equation}
where the weights $\lambda_{\mathrm{off}}, \lambda_{\mathrm{kp}}, \lambda_{\mathrm{s}}$ control the relative contributions of the individual components.

\paragraph{Objectness Learning}
A binary objectness map $o^* \in \{0,1\}^{G_h \times G_w}$ is defined such that $o^*_{uv}=1$ only at the responsible cell and $0$ elsewhere. Objectness is optimized using binary cross-entropy with per-cell weighting:
\begin{equation}
\mathcal{L}_{\mathrm{obj}} =
\frac{\sum_{u,v} w_{uv} \cdot \mathrm{BCE}(\hat{o}_{uv}, o^*_{uv})}
     {\sum_{u,v} w_{uv}},
\end{equation}
where the responsible cell is assigned weight $1$, background cells are down-weighted, and neighboring cells are excluded from supervision.

\paragraph{Keypoint Regression}
For each supervised cell $(u,v)\in\mathcal{S}$ and each keypoint $k$, the model predicts offsets $(\hat{\Delta} x_k, \hat{\Delta} y_k)$ relative to the cell. These are regressed to ground-truth offsets using a Smooth-$\ell_1$ loss:
\begin{equation}
\mathcal{L}_{\mathrm{offset}} =
\frac{1}{|\mathcal{S}|K}\sum_{(u,v)\in\mathcal{S}} \sum_{k=1}^{K}
\mathrm{SmoothL1}\!\left(
\hat{\Delta}^{(u,v)}_{k},\; \Delta^{*(u,v)}_{k}
\right).
\end{equation}

\paragraph{Confidence Estimation}
The model predicts both per-keypoint confidences $\hat{q}_k^{(u,v)}$ and a per-cell sample confidence $\hat{s}^{(u,v)}$. Their targets are derived from the geometric prediction error. For keypoints:
\begin{equation}
q_k^{*(u,v)} = f\!\left(d_k^{(u,v)}\right),
\end{equation}
where $d_k^{(u,v)}$ is the Euclidean distance (in pixels) between the predicted and ground-truth position of keypoint $k$. The confidence target is defined by a distance-decaying function
\begin{equation}
    f(d) =
    \begin{cases}
    \dfrac{\exp\!\left(\alpha \left(1 - \dfrac{d}{d_{\mathrm{th}}}\right)\right) - 1}{\exp(\alpha) - 1} & \text{if } d < d_{\mathrm{th}}, \\[6pt]
    0 & \text{otherwise,}
    \end{cases}
    \end{equation}
where $d_{\mathrm{th}}$ is a distance threshold and $\alpha$ controls the slope of the decay (in our experiments, $d_{\mathrm{th}} = 5$ pixels and $\alpha = 1$). This assigns high confidence to accurate predictions and suppresses confidence beyond the threshold.

The per-keypoint confidence loss is defined as
\begin{equation}
\mathcal{L}_{\mathrm{kp\text{-}conf}} =
\frac{1}{|\mathcal{S}|K} \sum_{(u,v)\in\mathcal{S}} \sum_{k=1}^{K}
\mathrm{SmoothL1}(\hat{q}_k^{(u,v)}, q_k^{*(u,v)}).
\end{equation}

Similarly, the sample-level confidence target is computed from the RMS keypoint error
\begin{equation}
d_{\mathrm{rms}}^{(u,v)} =
\sqrt{\frac{1}{K} \sum_{k=1}^{K} \left(d_k^{(u,v)}\right)^2},
\end{equation}
it is mapped through the same function
\begin{equation}
s^{*(u,v)} = f\!\left(d_{\mathrm{rms}}^{(u,v)}\right)
\end{equation}
and optimized as
\begin{equation}
\mathcal{L}_{\mathrm{sample\text{-}conf}} =
\frac{1}{|\mathcal{S}|}\sum_{(u,v)\in\mathcal{S}}
\mathrm{SmoothL1}(\hat{s}^{(u,v)}, s^{*(u,v)}).
\end{equation}
Gradients from confidence losses do not propagate into the offset predictions.

\paragraph{Classification Loss}
For each supervised cell $(u,v)\in\mathcal{S}$, the model predicts class logits $\hat{\mathbf{l}}^{(u,v)} \in \mathbb{R}^C$. Given the ground-truth class label $c^*$, the classification loss is:
\begin{equation}
\mathcal{L}_{\mathrm{cls}} =
\frac{1}{|\mathcal{S}|} \sum_{(u,v)\in\mathcal{S}}
\mathrm{CE}\left(\hat{\mathbf{l}}^{(u,v)}, c^*\right).
\end{equation}

\section{Larger Model Input and Output}
\label{sec:larger-input-output}

\begin{figure}
    \centering
    \includegraphics[width=\linewidth]{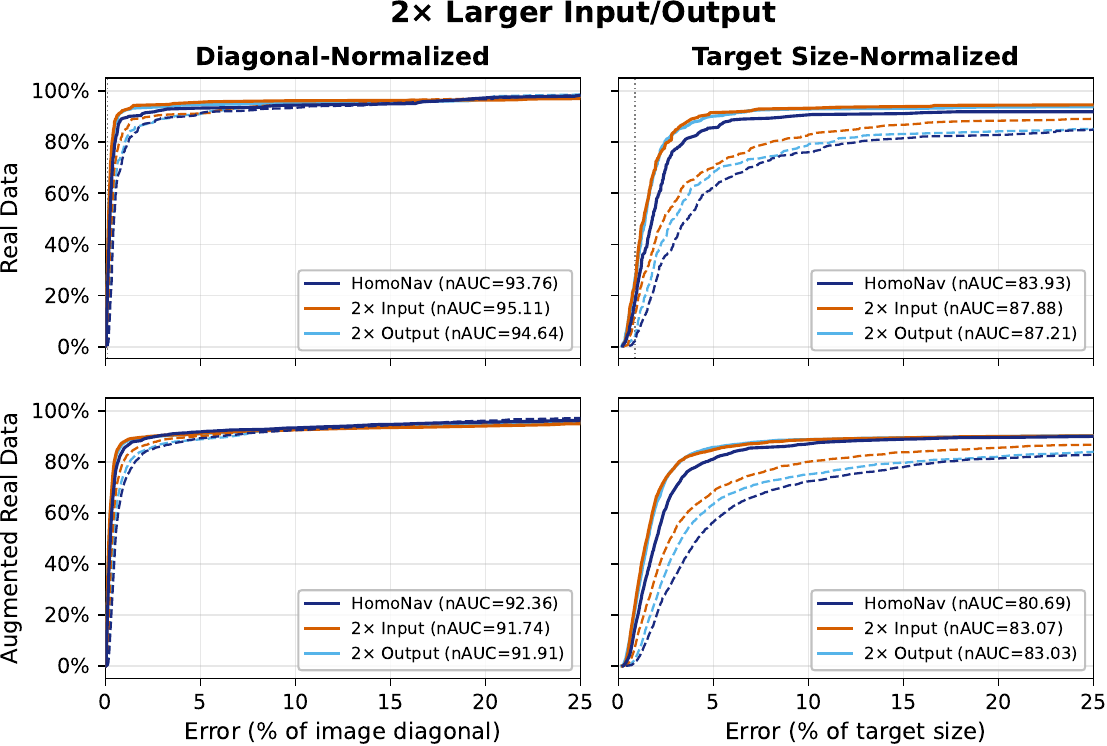}
    \caption{Evaluation of larger model input and output sizes for HomoNav using cumulative error curves. \emph{2$\times$ Input}: the backbone processes images of doubled resolution; \emph{2$\times$ Output}: the same backbone input, but the decoder and the output heatmaps have doubled resolution.}
    \label{fig:plot-larger-input-output}
\end{figure}

As a side experiment to the evaluation in the main paper, \myref{Figure}{fig:plot-larger-input-output} examines how much the limited resolution of the model constrains its precision.
In the \emph{2$\times$ Input} variant, the input resolution is doubled ($768 \times 512$) and the whole network scales accordingly, including the decoder and the output heatmaps ($192 \times 128$), at a substantially higher computational cost.
The \emph{2$\times$ Output} variant keeps the input and backbone unchanged, adding an upsampling stage with stem feature fusion to produce $192 \times 128$ heatmaps.
Both variants clearly improve over the default model on real data, most notably under target-size normalization (87.9 and 87.2 vs.\ 83.9 nAUC); on augmented data the gain is smaller under target-size normalization (83.1 and 83.0 vs.\ 80.7) and vanishes under diagonal normalization.
The more detailed heatmaps alone recover most of the gain in pass~2, suggesting that the output resolution is a major bottleneck for precise localization, while the larger input additionally improves pass~1, \ie the global discovery of small targets.
We nevertheless keep the default configuration as our main model, as it is better suited for real-time inference on mobile phones.
These results point to a clear direction for future work: affordable architectures that operate at a finer level of detail promise a substantial gain in precision.

\section{Supplementary Videos}
\label{sec:supplementary-videos}

The following three videos demonstrate localization and navigation with the HomoNav model.

\paragraph{Video 1: 3D-box visualization.}
Predicted keypoints, confidence indicators, and a projected 3D box illustrate localization under viewpoint changes and partial occlusion (\href{https://youtube.com/shorts/C9VQHBJB5SI}{YouTube video}).

\paragraph{Video 2: Precomputed navigation visualization.}
Na\-vi\-ga\-tion overlays guide alignment with the desired fra\-ming. The footage includes clips processed offline on an NVIDIA RTX A5500 GPU (\href{https://youtube.com/shorts/UBzbouS6jnQ}{YouTube video}).

\paragraph{Video 3: Live smartphone navigation.}
A live screencast shows navigation on a Samsung Galaxy S26 Ultra, with inference performed on the device (\href{https://youtube.com/shorts/hM2Kip5ypXQ}{YouTube video}).

\section{Detailed Quantitative Results}
\label{sec:detailed-results}

\myref{Tables}{tab:real-nauc} and~\ref{tab:real-augmented-nauc} provide detailed numerical results on Real and Real Augmented, complementing the cumulative error curves in the main paper and \myref{Appendix}{sec:larger-input-output}.
They cover baseline comparisons and ablations of the backbone, architecture, training procedure, and input/output resolution.
We report nAUC at error thresholds of 2.5\,\%, 5\,\%, 10\,\%, and 25\,\% under both image-diagonal and target-size normalization, allowing comparison at different localization tolerances.

RepViT performs best in most backbone comparisons, while the architecture and training ablations show gains from the multi-resolution heatmap design, two-pass pseudo-labeling, and Stable Warp.
Increasing input or output resolution further improves target-size-normalized accuracy.
HomoNav leads the baseline comparison under diagonal normalization and at the 10\,\% and 25\,\% target-size thresholds, while several matchers achieve higher nAUC at stricter target-size tolerances.

\begin{table*}[p]
    \centering
    \caption{
        nAUC on \emph{Real} at error thresholds of 2.5, 5, 10, and 25\,\%,
        under diagonal (Diag.) and target-size (Target) normalization.
        HomoNav and its variants use pass~2 inference; learned matchers use
        rotation test-time augmentation.
        Best results in each column within each group are bold.
    }
    \label{tab:real-nauc}

    \small
    \setlength{\tabcolsep}{3pt}
    \renewcommand{\arraystretch}{1.15}
    \sisetup{table-format=2.2, detect-weight=true, mode=text}


\begin{tabular*}{\textwidth}{@{\extracolsep{\fill}}cl*{8}{S}@{}}
    \toprule
    & Method               & \multicolumn{4}{c}{Diag.}                                             & \multicolumn{4}{c}{Target}                                            \\
    \cmidrule(lr){3-6}\cmidrule(l){7-10}
    &                      &           {2.5} &             {5} &            {10} &            {25} &           {2.5} &             {5} &            {10} &            {25} \\
    \midrule
    %
    \multirow{10}{*}[-1pt]{\rotatebox{90}{\footnotesize Baselines}}
    & HomoNav              & \bfseries 80.97 & \bfseries 86.90 & \bfseries 90.29 & \bfseries 93.76 &           31.90 &           56.32 & \bfseries 72.67 & \bfseries 83.93 \\
    & RoMa                 &           73.90 &           79.94 &           84.76 &           90.11 &           42.56 &           55.77 &           65.82 &           73.76 \\
    & SP+SG                &           72.01 &           75.89 &           78.07 &           79.72 & \bfseries 43.90 & \bfseries 57.22 &           65.74 &           72.30 \\
    & RoMa v2              &           62.36 &           68.11 &           72.99 &           78.65 &           37.66 &           48.36 &           55.72 &           63.04 \\
    & SP+LG                &           63.34 &           65.97 &           68.58 &           72.51 &           43.15 &           53.25 &           59.40 &           64.03 \\
    & SIFT                 &           59.08 &           62.23 &           64.89 &           72.45 &           38.97 &           49.57 &           56.19 &           60.51 \\
    & ALIKED+LG            &           58.60 &           61.87 &           64.68 &           69.89 &           36.95 &           47.67 &           54.55 &           60.10 \\
    & LoFTR                &           50.43 &           55.49 &           59.94 &           66.97 &           25.98 &           37.36 &           45.86 &           53.25 \\
    & ORB                  &           47.35 &           50.89 &           54.89 &           62.20 &           27.04 &           37.58 &           44.68 &           50.01 \\
    & DISK+LG              &           30.87 &           34.85 &           38.01 &           45.42 &           13.44 &           20.92 &           27.50 &           33.38 \\
    \midrule
    %
    \multirow{5}{*}[-1pt]{\rotatebox{90}{\footnotesize Backbones}}
    & RepViT-M1.5          & \bfseries 80.97 & \bfseries 86.90 & \bfseries 90.29 &           93.76 & \bfseries 31.90 & \bfseries 56.32 & \bfseries 72.67 & \bfseries 83.93 \\
    & EfficientFormerV2-L  &           79.42 &           86.00 &           90.03 & \bfseries 94.05 &           26.95 &           52.13 &           70.82 &           83.21 \\
    & EfficientFormerV2-S2 &           79.24 &           86.29 &           90.24 &           93.57 &           22.80 &           47.05 &           67.38 &           82.20 \\
    & MobileNetV4-M        &           74.93 &           82.13 &           87.32 &           92.15 &           25.64 &           47.76 &           65.45 &           78.08 \\
    & ResNet-18            &           67.51 &           76.96 &           83.11 &           88.34 &           18.07 &           38.48 &           56.86 &           71.42 \\
    \midrule
    %
    \multirow{4}{*}[-1pt]{\rotatebox{90}{\footnotesize Architectures}}
    & HomoNav              & \bfseries 80.97 & \bfseries 86.90 & \bfseries 90.29 & \bfseries 93.76 & \bfseries 31.90 & \bfseries 56.32 & \bfseries 72.67 & \bfseries 83.93 \\
    & Straight             &           77.13 &           84.15 &           88.26 &           91.69 &           24.00 &           47.96 &           66.57 &           80.14 \\
    & YOLO Straight        &           58.64 &           69.65 &           77.70 &           85.89 &           10.85 &           27.70 &           45.07 &           61.98 \\
    & YOLO MultiRes        &           58.31 &           69.41 &           77.73 &           86.39 &           11.48 &           28.08 &           45.28 &           62.10 \\
    \midrule
    %
    \multirow{5}{*}[-1pt]{\rotatebox{90}{\footnotesize Training}}
    & HomoNav              & \bfseries 80.97 & \bfseries 86.90 & \bfseries 90.29 & \bfseries 93.76 &           31.90 & \bfseries 56.32 & \bfseries 72.67 & \bfseries 83.93 \\
    & SIFT+RoMa v2 teacher &           78.83 &           84.80 &           88.30 &           91.44 & \bfseries 32.50 &           54.11 &           69.16 &           81.16 \\
    & w/o Stable Warp      &           70.30 &           79.93 &           86.34 &           91.92 &           12.06 &           34.52 &           56.60 &           75.06 \\
    & pass 1 labels        &           73.27 &           81.29 &           86.56 &           90.96 &           20.75 &           42.21 &           60.60 &           75.90 \\
    & Phase One            &           56.42 &           65.68 &           71.88 &           79.34 &           15.55 &           31.59 &           47.45 &           61.59 \\
    \midrule
    %
    \multirow{3}{*}[-1pt]{\rotatebox{90}{\footnotesize Resolution}}
    & HomoNav              &           80.97 &           86.90 &           90.29 &           93.76 &           31.90 &           56.32 &           72.67 &           83.93 \\
    & 2$\times$ Input      & \bfseries 86.02 & \bfseries 90.50 & \bfseries 93.20 & \bfseries 95.11 & \bfseries 41.98 & \bfseries 64.68 & \bfseries 78.58 & \bfseries 87.88 \\
    & 2$\times$ Output     &           85.03 &           89.59 &           92.24 &           94.64 &           41.35 &           63.92 &           77.98 &           87.21 \\
    \bottomrule
\end{tabular*}
\end{table*}

\begin{table*}[p]
    \centering
    \caption{
        nAUC on \emph{Real Augmented} at error thresholds of 2.5, 5, 10, and 25\,\%,
        under diagonal (Diag.) and target-size (Target) normalization.
        HomoNav and its variants use pass~2 inference; learned matchers use
        rotation test-time augmentation.
        Best results in each column within each group are bold.
    }
    \label{tab:real-augmented-nauc}

    \small
    \setlength{\tabcolsep}{3pt}
    \renewcommand{\arraystretch}{1.15}
    \sisetup{table-format=2.2, detect-weight=true, mode=text}


\begin{tabular*}{\textwidth}{@{\extracolsep{\fill}}cl*{8}{S}@{}}
    \toprule
    & Method               & \multicolumn{4}{c}{Diag.}                                             & \multicolumn{4}{c}{Target}                                            \\
    \cmidrule(lr){3-6}\cmidrule(l){7-10}
    &                      &           {2.5} &             {5} &            {10} &            {25} &           {2.5} &             {5} &            {10} &            {25} \\
    \midrule
    %
    \multirow{10}{*}[-1pt]{\rotatebox{90}{\footnotesize Baselines}}
    & HomoNav              & \bfseries 77.69 & \bfseries 84.31 & \bfseries 88.44 & \bfseries 92.36 &           27.62 &           51.28 & \bfseries 68.16 & \bfseries 80.69 \\
    & RoMa                 &           68.68 &           74.92 &           80.77 &           87.80 &           38.99 &           51.13 &           60.44 &           68.56 \\
    & SP+SG                &           69.76 &           73.22 &           75.79 &           78.16 & \bfseries 41.72 & \bfseries 55.18 &           63.95 &           70.53 \\
    & RoMa v2              &           62.00 &           67.23 &           71.73 &           77.35 &           37.13 &           48.02 &           55.72 &           62.92 \\
    & SP+LG                &           60.10 &           62.99 &           65.69 &           70.38 &           40.45 &           50.71 &           56.83 &           61.20 \\
    & SIFT                 &           52.76 &           55.74 &           59.05 &           67.62 &           33.21 &           43.19 &           49.70 &           54.27 \\
    & ALIKED+LG            &           54.46 &           57.56 &           60.04 &           64.57 &           33.55 &           44.25 &           51.21 &           56.11 \\
    & LoFTR                &           46.98 &           51.47 &           55.40 &           62.60 &           24.31 &           34.80 &           42.69 &           49.43 \\
    & ORB                  &           40.78 &           45.18 &           49.75 &           58.31 &           20.79 &           30.40 &           37.63 &           43.62 \\
    & DISK+LG              &           26.33 &           29.45 &           32.46 &           40.28 &           11.76 &           18.07 &           23.29 &           28.15 \\
    \midrule
    %
    \multirow{5}{*}[-1pt]{\rotatebox{90}{\footnotesize Backbones}}
    & RepViT-M1.5          & \bfseries 77.69 & \bfseries 84.31 & \bfseries 88.44 & \bfseries 92.36 & \bfseries 27.62 & \bfseries 51.28 & \bfseries 68.16 & \bfseries 80.69 \\
    & EfficientFormerV2-L  &           76.00 &           83.28 &           87.73 &           91.82 &           23.35 &           46.98 &           65.99 &           79.71 \\
    & EfficientFormerV2-S2 &           74.28 &           82.01 &           86.53 &           90.46 &           19.94 &           43.43 &           62.92 &           77.70 \\
    & MobileNetV4-M        &           71.63 &           79.28 &           84.19 &           89.09 &           21.58 &           43.36 &           61.22 &           74.80 \\
    & ResNet-18            &           63.85 &           73.36 &           79.65 &           85.72 &           14.83 &           34.56 &           52.42 &           67.93 \\
    \midrule
    %
    \multirow{4}{*}[-1pt]{\rotatebox{90}{\footnotesize Architectures}}
    & HomoNav              & \bfseries 77.69 & \bfseries 84.31 & \bfseries 88.44 & \bfseries 92.36 & \bfseries 27.62 & \bfseries 51.28 & \bfseries 68.16 & \bfseries 80.69 \\
    & Straight             &           72.18 &           80.14 &           85.32 &           90.14 &           20.67 &           43.01 &           61.43 &           75.80 \\
    & YOLO Straight        &           53.68 &           65.59 &           74.91 &           84.62 &            8.99 &           23.71 &           40.81 &           58.05 \\
    & YOLO MultiRes        &           54.59 &           66.30 &           75.43 &           84.74 &            8.94 &           24.27 &           41.64 &           58.65 \\
    \midrule
    %
    \multirow{5}{*}[-1pt]{\rotatebox{90}{\footnotesize Training}}
    & HomoNav              & \bfseries 77.69 & \bfseries 84.31 & \bfseries 88.44 & \bfseries 92.36 & \bfseries 27.62 & \bfseries 51.28 & \bfseries 68.16 & \bfseries 80.69 \\
    & SIFT+RoMa v2 teacher &           71.84 &           78.82 &           83.09 &           87.50 &           26.26 &           47.16 &           62.90 &           75.12 \\
    & w/o Stable Warp      &           66.40 &           76.84 &           83.35 &           89.01 &            9.31 &           31.00 &           52.51 &           71.34 \\
    & pass 1 labels        &           68.67 &           77.43 &           83.28 &           89.26 &           16.93 &           37.48 &           55.89 &           71.57 \\
    & Phase One            &           52.26 &           61.51 &           67.66 &           75.19 &           12.04 &           26.53 &           41.90 &           57.04 \\
    \midrule
    %
    \multirow{3}{*}[-1pt]{\rotatebox{90}{\footnotesize Resolution}}
    & HomoNav              &           77.69 &           84.31 &           88.44 & \bfseries 92.36 &           27.62 &           51.28 &           68.16 &           80.69 \\
    & 2$\times$ Input      & \bfseries 81.07 & \bfseries 85.78 & \bfseries 88.86 &           91.74 & \bfseries 37.70 & \bfseries 59.45 & \bfseries 73.32 & \bfseries 83.07 \\
    & 2$\times$ Output     &           80.45 &           85.45 &           88.71 &           91.91 &           36.17 &           58.87 &           73.23 &           83.03 \\
    \bottomrule
\end{tabular*}
\end{table*}

\end{document}